\documentclass[12pt]{article}

\usepackage{graphicx}
\usepackage{amssymb}
\usepackage{amscd}
\usepackage{mathrsfs}
\usepackage{longtable,lscape}
\usepackage{amsthm}
\usepackage{amsfonts}
\usepackage{amsmath}
\usepackage{bbm}
\usepackage{float}
\usepackage{subfig}
\usepackage{url}
\usepackage[authoryear,round]{natbib}
\usepackage{hyperref}
\usepackage{lineno}
\usepackage{csquotes}
\usepackage{wrapfig}
\usepackage{tabularx}
\usepackage{geometry}
\usepackage{booktabs}

\title{A Contextual Updating Explanation for Entanglement and Bose--Einstein Statistics in Language}
\author{Sandro Sozzo\footnote{Department of Humanities and Cultural Heritage (DIUM) and Centre CQSCS, University of Udine, Vicolo Florio 2/B, 33100 Udine, Italy; email address: sandro.sozzo@uniud.it}}
\date{\today}

\begin{document}
\maketitle

\begin{abstract}
\emph{Entanglement} and \emph{Bose--Einstein statistics}, traditionally regarded as peculiar features of micro-physical systems, have also been identified in conceptual and linguistic domains. In this article, we bring together empirical and theoretical results on these two phenomena and propose a \emph{unified explanation} of their emergence in language based on the mechanism of \emph{contextual updating}. We first review empirical studies of conceptual combinations using Italian linguistic corpora, where violations of \emph{Bell-type inequalities} reveal non-classical correlations between the component concepts. We then present a \emph{quantum-theoretic framework} in Hilbert space that accounts for these correlations through entangled states and measurements. Next, we study the distribution of word frequencies in a selected Italian literary text, comparing the Bose--Einstein and Maxwell--Boltzmann models and the effect of word randomization on the observed pattern. We subsequently present a quantum model of these distributions in terms of a \emph{bosonic Fock space}. Finally, we argue that both entanglement and Bose--Einstein behaviour can be understood as manifestations of a common process of contextual updating, through which the meanings of conceptual entities are continuously specified and transformed by their interactions within a larger semantic whole. This perspective suggests that quantum structures in language may reflect fundamental properties of the dynamics of meaning.
\end{abstract}

\noindent\textbf{Keywords:} Quantum cognition, entanglement, Bose--Einstein statistics, contextual updating, language, conceptual combinations

\section{Introduction}\label{sec:introduction}

Entanglement and Bose--Einstein statistics are generally regarded as distinctive features of quantum mechanics (QM). Entanglement is associated with the non-separability of the component entities of a composite entity and can be empirically detected through violations of Bell's inequalities \citep{bell1964,clauserhorneshimonyholt1969}. Bose--Einstein statistics describes the occupation of available micro-states by identical bosons, departing from the statistical independence that characterizes the Maxwell--Boltzmann description. Recent investigations in quantum cognition indicate that these two phenomena structurally emerge also in conceptual-linguistic domains \citep{aertsbeltran2020,aertsetal2019,aertsarguellesbeltransassolisozzo2025a,aertsgerienteleporinisozzo2025}.

Language offers a particularly appropriate domain in which to investigate these structures. Words carry meaning, but the meaning of a conceptual combination and, more generally, of a piece of text, is not generally determined by independently considering its constituent words. The context provided by a combination specifies the meaning of its component concepts, while the introduction of further words modifies the meaning of the combination as a whole. We refer to this progressive specification of meaning as \emph{contextual updating}. In previous work, entanglement was interpreted as a manifestation of contextual updating in the composition of conceptual entities, whereby the components collaborate in the formation of a meaningful whole \citep{aertsetal2019,aertsarguellesbeltrangerientesozzo2023a}. We consider here whether the same mechanism also helps to explain the Bose--Einstein statistical behaviour observed in large texts. This investigation is situated within the unified quantum-theoretic perspective for human cognition developed by the author in collaboration \citep{aertssozzo2027}, encompassing language, perception, reasoning, probabilistic judgement, decision-making, and artificial language. The present article focuses specifically on entanglement and Bose--Einstein indistinguishability in language and their unified explanation in terms of contextual updating.

The first empirical phenomenon concerns \emph{entanglement in language}. Bell-type tests on conceptual combinations can be performed by treating their different exemplifications as possible outcomes of coincidence measurements. The probabilities estimated from occurrences in linguistic corpora violate the Clauser--Horne--Shimony--Holt (CHSH) inequality, indicating correlations that cannot be described through the corresponding Kolmogorovian probability model \citep{aertsgerienteleporinisozzo2025}. These results call for a quantum representation that can include entangled states and, when the marginal law conditions are violated, entangled measurements. The appropriate Hilbert space framework provides this representation without requiring the linguistic situation to be understood as a literal spatial separation of physical entities \citep{aertsetal2019}.

The second phenomenon concerns \emph{Bose--Einstein indistinguishability in language}. In the statistical representation of a text, the different words are associated with micro-states, and their numbers of appearance with occupation numbers of conceptual entities, or \emph{cognitons}. Empirical studies of word distributions have shown that Bose--Einstein statistics offers an effective description of these occupation numbers, whereas the Maxwell--Boltzmann distribution generally provides a poorer account of the observed concentration in the lower energy levels \citep{aertsbeltran2020,aertsbeltran2022b,aertsarguellesbeltransassolisozzo2025b}. In this interpretation, different occurrences of the same word are considered indistinguishable, as they refer to the same concept, whereas different words refer to different concepts, hence they are distinguishable. The relevant question is how the lack of statistical independence between word occurrences may originate in their participation in the meaning of the text as a whole.

Our purpose in this article is to bring these two lines of investigation into a single empirical, mathematical and explanatory account, focused on Italian language. For entanglement, we consider a Bell-type information retrieval test on the conceptual combination {\it The Animal Acts} ({\it L'Animale fa un Verso}), using the Italian corpora CORIS/CODIS, PAIS\`A and Italian Web 2020. For Bose--Einstein statistics, we concentrate on the literary text ``Senilit\`a'' taken from the Italian corpus Biblioteca Italiana (BibIt) and briefly examine how the observed occupation numbers change under word randomization. We also present the quantum models needed to represent the two phenomena: a Hilbert space model for the Bell-type correlations and a bosonic Fock space model for the lexical occupation numbers. These models have distinct mathematical roles, but their results suggest an interpretation in which contextual updating is the common explanatory mechanism. The empirical fits and quantum representations are distinguished throughout from this explanatory hypothesis.

The article is organized as follows. We first report the empirical test of entanglement in Italian corpora and develop its quantum representation. Then, we interpret entanglement as a phenomenon of contextual updating. Next, we study Bose--Einstein statistics in the text ``Senilit\`a'', including the effect of word randomization, and elaborate the corresponding second quantization model. Finally, we discuss the origin of Bose--Einstein statistics in language in terms of contextual updating and its relation to the collaboration of words in forming a meaningful text.

\section{Entanglement in Language: Empirical Evidence from Italian Corpora}
\label{sec:italian-entanglement}
The corpus-based investigation considers conceptual combinations as composite entities and uses the observed frequencies of linguistic expressions to estimate the probabilities of joint outcomes in a Bell-type test. For four coincidence measurements $AB$, $AB'$, $A'B$, and $A'B'$, we assign values $+1$ and $-1$ to the joint outcomes and compute
\begin{equation}\label{correlationfunction}
E(X,Y)=\mu(X_1Y_1)-\mu(X_1Y_2)-\mu(X_2Y_1)+\mu(X_2Y_2)
\end{equation}
where $X=A,A'$ and $Y=B,B'$, and $\mu(X_iY_j)$ denotes the relative frequency of outcome $X_iY_j$, which is interpreted as an estimation of the corresponding probability. The CHSH factor is
\begin{equation}\label{chshfactor}
\Delta_{\mathrm{CHSH}}=E(A',B')+E(A',B)+E(A,B')-E(A,B)
\end{equation}
which should satisfy the CHSH inequality
\begin{equation}\label{chsh}
-2\leq\Delta_{\mathrm{CHSH}}\leq 2
\end{equation}
in a classical probabilistic representation. 

The empirical results presented below follow the Italian-corpus study in \citet{aertsgerienteleporinisozzo2025}. In this study, a Bell-type information retrieval test was performed using selected corpora of Italian language, namely, CORIS/CODIS, PAISÀ, and Italian Web 2020.\footnote{All three corpora are freely accessible online. Specifically, CORIS/CODIS can be consulted at \url{https://corpora.ficlit.unibo.it/coris_eng.html}, PAISÀ at \url{https://www.corpusitaliano.it/en/index.html}, and Italian Web 2020 at \url{https://www.sketchengine.eu/ittenten-italian-corpus/}}

The corpus CORIS/CODIS concerns written Italian language and has been publicly accessible online since September 2001. Initiated in 1998 by R. Rossini Favretti, the project aimed at developing a comprehensive and representative reference corpus of contemporary written Italian, designed for ease of access and use. The corpus, now containing 165 million words, is regularly updated every three years through an embedded monitoring corpus. It is composed of a collection of authentic and widely used electronic texts, carefully selected to reflect usage of contemporary Italian language.

The corpus PAISÀ is a large corpus of contemporary Italian texts from the web. It was created within the project that holds the same name (PAISÀ is the acronym of ``Piattaforma per l’Apprendimento dell’Italiano Su corpora Annotati'', or platform for learning of Italian language on annotated corpora) with the aim of providing a large resource of freely available Italian texts for language learning by studying authentic text materials. The corpus has a dimension of around 250 million tokens and contains freely available and distributable web texts, collected in September/October 2010.

The corpus Italian Web 2020, also known as ItTenTen20, is part of the corpus manager Sketch Engine and, more specifically, it is the Italian language version of the TenTen Corpus Family, which includes more than 50 languages. All corpora in this family are prepared according to the same criteria. The Italian corpus, whose most recent version contains 12.4 billion words, is made up of texts collected from the web in November/December 2019 and December 2020. Its sample texts were checked manually and content with poor quality text was removed.

For each of these three corpora, we considered {\it The Animal Acts}, understood as the combination of the individual concepts {\it Animal}
and {\it Acts}, using the corresponding Italian translations. We then selected two pairs of exemplars, or items, of {\it Animal},
namely, ({\it Dog}, {\it Wolf}) and ({\it Rooster}, {\it Cat}), and two pairs of items of {\it Acts}, namely, ({\it Sings}, {\it Barks}) and ({\it Howls}, {\it Meows}).%
\footnote{The selected items differ from those used in previous studies on {\it The Animal Acts} \citep{aertssozzo2011,aertssozzo2014,aertsetal2019,aertsbeltrangerientesozzo2021,aertsarguellesbeltrangerientesozzo2023b,aertsleporinisozzo2025,aertsarguellesbeltrangerienteleporinisassolisozzo2026}. This choice was motivated by the aim of selecting items more
closely aligned with Italian linguistic and cultural contexts.} Hereafter, we will use the English names of the concepts and their items for ease of exposition, though all corpus searches were performed using their Italian translations.

In the following, we describe the four coincidence measurements and their outcomes of the Bell-type test we performed, focusing on the corpus Italian Web 2020, for the sake of brevity. We stress, however, that exactly the same procedure was repeated with the corpora CORIS/CODIS and PAISÀ. Table \ref{entanglementtab5} reports the obtained data.\footnote{In the retrieval procedure, a maximum distance of nine words between the two lemmas was considered. The retrieved occurrences were subsequently checked to eliminate false positives.}

The coincidence measurement $AB$ was performed by retrieving from Italian Web 2020 the frequencies of occurrence of the four expressions corresponding to {\it The Dog Sings} (outcome $A_1B_1$), {\it The Dog Barks} (outcome $A_1B_2$), {\it The Wolf Sings} (outcome $A_2B_1$), and {\it The Wolf Barks} (outcome $A_2B_2$). For each corpus, the number of occurrences of each expression was divided by the total number of occurrences of the four expressions belonging to this measurement. The resulting relative frequencies provide estimates of the \emph{probabilities of appearance} $\mu(A_iB_j)$, $i,j=1,2$. Assigning the numerical value $+1$ to the outcomes $A_1B_1$ and $A_2B_2$, and $-1$ to $A_1B_2$ and $A_2B_1$, we obtain
\begin{equation}\label{AB_Test_Italian}
E(A,B)=\mu(A_1B_1)-\mu(A_1B_2)-\mu(A_2B_1)+\mu(A_2B_2)=-0.8995
\end{equation}

The coincidence measurement $AB'$ was performed by retrieving the frequencies of occurrence of {\it The Dog Howls} (outcome $A_1B'_1$), {\it The Dog Meows} (outcome $A_1B'_2$), {\it The Wolf Howls} (outcome $A_2B'_1$), and {\it The Wolf Meows} (outcome $A_2B'_2$). The relative frequencies of these four expressions estimate $\mu(A_iB'_j)$, $i,j=1,2$. The value $+1$ was attributed to the outcomes $A_1B'_1$ and $A_2B'_2$, and $-1$ to $A_1B'_2$ and $A_2B'_1$. This gives
\begin{equation}\label{ABprime_Test_Italian}
E(A,B')=\mu(A_1B'_1)-\mu(A_1B'_2)-\mu(A_2B'_1)+\mu(A_2B'_2)=-0.0887
\end{equation}

The coincidence measurement $A'B$ was performed by retrieving the frequencies of occurrence of {\it The Rooster Sings} (outcome $A'_1B_1$), {\it The Rooster Barks} (outcome $A'_1B_2$), {\it The Cat Sings} (outcome $A'_2B_1$), and {\it The Cat Barks} (outcome $A'_2B_2$). The corresponding relative frequencies estimate $\mu(A'_iB_j)$, $i,j=1,2$. Assigning $+1$ to $A'_1B_1$ and $A'_2B_2$, and $-1$ to $A'_1B_2$ and $A'_2B_1$, yields
\begin{equation}\label{AprimeB_Test_Italian}
E(A',B)=\mu(A'_1B_1)-\mu(A'_1B_2)-\mu(A'_2B_1)+\mu(A'_2B_2)=0.9440
\end{equation}

The coincidence measurement $A'B'$ was performed by retrieving the frequencies of occurrence of {\it The Rooster Howls} (outcome $A'_1B'_1$), {\it The Rooster Meows} (outcome $A'_1B'_2$), {\it The Cat Howls} (outcome $A'_2B'_1$), and {\it The Cat Meows} (outcome $A'_2B'_2$). Their relative frequencies estimate $\mu(A'_iB'_j)$, $i,j=1,2$. The outcomes $A'_1B'_1$ and $A'_2B'_2$ were assigned $+1$, while $A'_1B'_2$ and $A'_2B'_1$ were assigned $-1$. Consequently,
\begin{equation}\label{AprimeBprime_Test_Italian}
E(A',B')=\mu(A'_1B'_1)-\mu(A'_1B'_2)-\mu(A'_2B'_1)+\mu(A'_2B'_2)=0.9844
\end{equation}
Using Equations (\ref{AB_Test_Italian})--(\ref{AprimeBprime_Test_Italian}), we get, for the CHSH factor in Equation (\ref{chshfactor}),
\begin{equation}
\Delta_{\mathrm{CHSH}}=E(A',B')+E(A',B)+E(A,B')-E(A,B)=2.7392
\end{equation}
for the corpus Italian Web 2020, which is below \emph{Tsirel'son's bound} $2 \sqrt{2} \approx 2.8284$ \citep{tsirelson1980,tsirelson1987}, but sufficient to \emph{violate} the CHSH inequality. As Table \ref{entanglementtab5} shows, PAISÀ also violates the CHSH inequality, with $\Delta_{\mathrm{CHSH}}=2.8094$, while remaining below Tsirel'son's bound. Finally, the CORIS/CODIS corpus yields $\Delta_{\mathrm{CHSH}}=3.1998$, exceeding both bounds.

\begin{table}
\small
\begin{minipage}{\linewidth}
\caption{Statistical data for the information retrieval Bell-type test on the Italian translation of the conceptual combination {\it The Animal Acts}, using the three Italian corpora \citep{aertsgerienteleporinisozzo2025}. All three CHSH values violate the classical bound of 2.}
\label{entanglementtab5}
\centering
\setlength{\tabcolsep}{4pt}
\begin{tabular}{@{}l@{\hspace{8pt}}l@{\hspace{10pt}}c@{\hspace{10pt}}c@{\hspace{10pt}}c@{}}
\hline
\multicolumn{2}{c}{%
\shortstack{Bell-type test\\
on {\it The Animal Acts}}} &
CORIS/CODIS &
PAISÀ &
\shortstack{Italian\\Web 2020} \\
\hline
\hline

\multicolumn{5}{c}{Coincidence measurement $AB$} \\
\hline
{\it The Dog Sings}       & $\mu(A_1B_1)$  & 0.0070 & 0.0240 & 0.0370 \\
{\it The Dog Barks}       & $\mu(A_1B_2)$  & 0.9932 & 0.9762 & 0.9364 \\
{\it The Wolf Sings}      & $\mu(A_2B_1)$  & 0      & 0      & 0.0133 \\
{\it The Wolf Barks}      & $\mu(A_2B_2)$  & 0      & 0      & 0.0132 \\
\hline
\multicolumn{2}{c}{$E(A,B)$} & $-0.9862$ & $-0.9522$ & $-0.8995$ \\
\hline
\hline

\multicolumn{5}{c}{Coincidence measurement $AB'$} \\
\hline
{\it The Dog Howls}       & $\mu(A_1B'_1)$ & 0.6250 & 0.4286 & 0.4550 \\
{\it The Dog Meows}       & $\mu(A_1B'_2)$ & 0      & 0      & 0.0226 \\
{\it The Wolf Howls}      & $\mu(A_2B'_1)$ & 0.3750 & 0.5714 & 0.5217 \\
{\it The Wolf Meows}      & $\mu(A_2B'_2)$ & 0      & 0      & 0.0006 \\
\hline
\multicolumn{2}{c}{$E(A,B')$} & $0.2500$ & $-0.1428$ & $-0.0887$ \\
\hline
\hline

\multicolumn{5}{c}{Coincidence measurement $A'B$} \\
\hline
{\it The Rooster Sings}   & $\mu(A'_1B_1)$ & 0.9818 & 1 & 0.9534 \\
{\it The Rooster Barks}   & $\mu(A'_1B_2)$ & 0      & 0 & 0.0012 \\
{\it The Cat Sings}       & $\mu(A'_2B_1)$ & 0.0182 & 0 & 0.0268 \\
{\it The Cat Barks}       & $\mu(A'_2B_2)$ & 0      & 0 & 0.0186 \\
\hline
\multicolumn{2}{c}{$E(A',B)$} & $0.9636$ & $1$ & $0.9440$ \\
\hline
\hline

\multicolumn{5}{c}{Coincidence measurement $A'B'$} \\
\hline
{\it The Rooster Howls}   & $\mu(A'_1B'_1)$ & 0 & 0 & 0.0006 \\
{\it The Rooster Meows}   & $\mu(A'_1B'_2)$ & 0 & 0 & 0 \\
{\it The Cat Howls}       & $\mu(A'_2B'_1)$ & 0 & 0 & 0.0078 \\
{\it The Cat Meows}       & $\mu(A'_2B'_2)$ & 1 & 1 & 0.9916 \\
\hline
\multicolumn{2}{c}{$E(A',B')$} & $1$ & $1$ & $0.9844$ \\
\hline
\hline

\multicolumn{2}{c}{$\Delta_{\mathrm{CHSH}}$} & 3.1998 & 2.8094 & 2.7392 \\
\hline
\end{tabular}
\end{minipage}
\end{table}

An additional feature of the empirical data is the violation of the \emph{marginal law conditions} \citep{debarrosholik2020}. In a Bell-type test, marginal law conditions require that the probabilities for the outcomes of one component measurement do not depend on which measurement is considered for the other component. In the notation used above, they read
\begin{align}
\sum_{j=1,2}\mu(X_iY_j)&=\sum_{j=1,2}\mu(X_iY'_j) \label{eq:marginal-x}\\
\sum_{i=1,2}\mu(X_iY_j)&=\sum_{i=1,2}\mu(X'_iY_j)\label{eq:marginal-y}
\end{align}
for the corresponding pairs of coincidence measurements, with $i,j=1,2$, $X,X'=A,A'$ and $Y,Y'=B,B'$. For example, the marginal law condition for the outcome $A_1$ reads
\begin{equation}\label{italian_marginal_law}
\mu(A_1B_1)+\mu(A_1B_2)=\mu(A_1B'_1)+\mu(A_1B'_2)
\end{equation}
However, the data for Italian Web 2020 in Table \ref{entanglementtab5} give
\begin{equation}\label{italian_marginal_violation}
\begin{aligned}
\mu(A_1B_1)+\mu(A_1B_2)&=0.0370+0.9364=0.9734\\
\mu(A_1B'_1)+\mu(A_1B'_2)&=0.4550+0.0226=0.4776
\end{aligned}
\end{equation}
which clearly violates Equation (\ref{italian_marginal_law}). Violations of the marginal law conditions are frequently observed in Bell-type tests on conceptual entities, including tests with human participants and tests based on document retrieval. We have argued in several papers \citep{aertsetal2019,aertsarguellesbeltrangerientesozzo2023b,aertsgerienteleporinisozzo2025,aertsleporinisozzo2025,aertsarguellesbeltrangerienteleporinisassolisozzo2026} that the violation of the marginal law conditions, in either physical or conceptual-linguistic domains, does not, in itself, invalidate the interpretation of a CHSH violation in terms of non-classicality and entanglement within our theoretical framework. Furthermore, a violation of these conditions should not be automatically identified with the possibility of physical signaling between spatially separated systems.

The joint violation of the CHSH inequality and the marginal law conditions specifies the kind of entanglement that the quantum-theoretic framework in the following section must account for. In particular, relative to a fixed identification of $\mathbb{C}^4$ with $\mathbb{C}^2\otimes\mathbb{C}^2$, the observed marginal law violations exclude a representation in which all four coincidence measurements are product measurements acting on one and the same pre-measurement state. Hence, entanglement cannot be confined to the state alone: entangled coincidence measurements must also be considered. We will develop a Hilbert space representation involving both an entangled state and entangled coincidence measurements, and discuss their relation to contextual updating.

These findings thus rule out a single Kolmogorovian probability representation satisfying the assumptions underlying the CHSH inequality and motivate a more general quantum-theoretic model. In particular, the value $\Delta_{\mathrm{CHSH}}=3.1998$ in CORIS/CODIS exceeds Tsirel'son's bound for product measurements, further motivating the treatment of coincidence measurements as entangled. The explicit Hilbert space representation will be presented in the following section.

\section{A Quantum Model of Entanglement in Language}\label{sec:quantum-entanglement}
In this section, we introduce a theoretical framework that enables the quantum representation of a Bell-type situation in its generality. It also provides the mathematical foundation for the Hilbert space modelling of the empirical data in the previous section.

The quantum-theoretic framework for Bell-type situations builds upon the general perspective on human cognition \citep{aertssozzo2027}, and its construction unfolds through the implementation of three main steps, as detailed below.

(i) Identify, within the situation under study, the composite entity together with the individual entities that constitute it.

(ii) Characterize, for the composite entity, the relevant states, measurements, and outcome probabilities.

(iii) Represent these entities, states, measurements, and outcome probabilities within the Hilbert space formalism.

We illustrate the procedure with the conceptual combination {\it The Animal Acts}.

(1) The combination {\it The Animal Acts} is considered as a composite entity made up of the individual entities {\it Animal} and {\it Acts}. 

(2) The meaning context provided by the combination {\it The Animal Acts} prepares the composite entity in an initial state $p$, describing the general situation of an animal producing a recognizable sound. In the coincidence measurement $XY$, $X=A,A'$, $Y=B,B'$, the linguistic selection of an example acts as a measurement context for the entity. This contextual interaction generally transforms $p$ into an outcome state $p_{X_iY_j}$. For example, the outcome $A_1B_2$ in $AB$ corresponds to {\it The Dog Barks} (see the previous section), describing the more concrete situation of a dog that barks.

More generally, for every $X=A,A'$, $Y=B,B'$, the coincidence measurement $XY$ has 4 possible outcomes $X_iY_j$ and 4 outcome states, or eigenstates, $p_{X_iY_j}$, $i,j=1,2$. The observed frequencies of occurrence in the Italian corpora yield the relative frequencies $\mu(X_iY_j)$, which are used as the empirical probabilities $P_p(X_iY_j)$ in the model.

(3) We have thus identified the entities, the initial state, the coincidence measurements, the outcome probabilities, and the eigenstates that are relevant to the situation concerning {\it The Animal Acts}. The next step is to construct a representation in Hilbert space that serves as a quantum model for the specific data under consideration. Specifically, the entity {\it The Animal Acts} is associated with a complex Hilbert space, and the initial state $p$ is represented by a unit vector in this space. For every $X=A,A'$, $Y=B,B'$, the coincidence measurement $XY$ is represented by a self-adjoint operator or, equivalently, by its spectral decomposition, on the Hilbert space, where the eigenvectors represent the eigenstates of $XY$. Finally, the outcome probabilities are obtained from Born's rule of quantum probability.

Regarding the quantum representation above, we first note that, since, for every $X=A,A'$, $Y=B,B'$, the measurement $XY$ has 4 outcomes $X_iY_j$, $i,j=1,2$, the entity {\it The Animal Acts}, considered as a whole, is associated with the complex Hilbert space $\mathbb{C}^{4}$ of all ordered 4-tuples of complex numbers. Each state $p$ of {\it The Animal Acts} is then represented by a unit vector in $\mathbb{C}^{4}$, and each coincidence measurement on {\it The Animal Acts} is represented by a self-adjoint operator or, equivalently, by its spectral decomposition, on $\mathbb{C}^{4}$. 

On the other hand, for every $i,j=1,2$, the outcome $X_iY_j$ is obtained by juxtaposing the individual outcomes $X_i$ and $Y_j$. For example, {\it The Dog Barks} is obtained by syntactically juxtaposing {\it Dog} and {\it Barks}. This defines a 2-outcome measurement $X$, $X=A,A'$, on the entity {\it Animal}, and a 2-outcome measurement $Y$, $Y=B,B'$, on the entity {\it Acts}. Consequently, each individual entity is associated with the complex Hilbert space $\mathbb{C}^{2}$ of all ordered pairs of complex numbers. Had we performed separate measurements on {\it Animal} and {\it Acts}, the Hilbert space formalism would prescribe that the composite entity {\it The Animal Acts} be associated with the tensor product $\mathbb{C}^{2} \otimes \mathbb{C}^{2}$. However, in the present study, we address the \emph{identification problem}, namely, how the composite entity {\it The Animal Acts} can be decomposed into the individual entities {\it Animal} and {\it Acts} in such a way that these entities can be recognised through measurements performed on the composite entity itself. In this sense, we deal with a problem that is the inverse of the standard procedure in Bell-type situations in physics, where one typically constructs or, better, composes, the measurements on a composite entity from those performed on its individual components. 

From a mathematical point of view, the Hilbert spaces $\mathbb{C}^{4}$ and $\mathbb{C}^{2}\otimes\mathbb{C}^{2}$ are isomorphic, where each isomorphism is defined by the relationship between the corresponding orthonormal (ON) bases. The states of {\it The Animal Acts} are represented by unit vectors of $\mathbb{C}^{4}$, hence of $\mathbb{C}^{2}\otimes\mathbb{C}^{2}$, which contains both vectors representing product states and vectors representing entangled states.

Moreover, the Hilbert space $L(\mathbb{C}^{4})$ of all linear operators on $\mathbb{C}^{4}$, equipped with the Hilbert--Schmidt inner product, is isomorphic to the tensor product $L(\mathbb{C}^{2})\otimes L(\mathbb{C}^{2})$, where $L(\mathbb{C}^{2})$ is likewise equipped
with the Hilbert--Schmidt inner product. Within this representation, self-adjoint operators can represent both product measurements and
entangled measurements, depending on their spectral structure with respect to the chosen isomorphism between $\mathbb{C}^{4}$ and
$\mathbb{C}^{2}\otimes\mathbb{C}^{2}$.

Let $I: \mathbb{C}^{4} \longrightarrow \mathbb{C}^{2} \otimes \mathbb{C}^{2}$ be an isomorphism mapping a given ON basis of $\mathbb{C}^{4}$ onto a given ON basis of $\mathbb{C}^{2} \otimes \mathbb{C}^{2}$. Using the tensor product structure, a state $p$, represented by the unit vector $|p\rangle \in {\mathbb C}^4$, is a \emph{product state with respect to $I$}, if two states $p_A$ and $p_B$, represented by the unit vectors $|p_A\rangle \in {\mathbb C}^2$ and $|p_B\rangle \in {\mathbb C}^2$, respectively, exist such that 
\begin{equation}
I|p\rangle=|p_A\rangle\otimes|p_B\rangle 
\end{equation}
Otherwise, $p$ is an \emph{entangled state with respect to $I$}. A measurement $e$, represented by the self-adjoint operator ${\mathcal E}$ on ${\mathbb C}^4$, is a \emph{product measurement with respect to $I$}, if two measurements $e_X$ and $e_Y$, represented by the self-adjoint operators  ${\mathcal E}_X$ and ${\mathcal E}_Y$, respectively, on ${\mathbb C}^2$ exist such that 
\begin{equation}
I{\mathcal E}I^{-1}={\mathcal E}_X \otimes {\mathcal E}_Y
\end{equation}
Otherwise, $e$ is an \emph{entangled measurement with respect to $I$}. Thus, the notion of entanglement depends \emph{crucially} on the isomorphism that is used to identify individual entities within a given composite entity. 

With reference to a Bell-type situation, one can prove that, if the coincidence measurements ${XY}$ and  ${XY'}$, $X=A,A'$, $Y,Y'=B,B'$, $Y \ne Y'$, are product measurements with respect to the isomorphism $I$, then, for every state $p$ of the composed entity, the marginal law conditions for the outcomes of $X$ in Equation (\ref{eq:marginal-x}) are satisfied. In a similar way, if the coincidence measurements $XY$ and  $X'Y$, $X,X'=A,A'$, $Y=B,B'$, $X \ne X'$, are product measurements with respect to the isomorphism $I$, then, for every state $p$ of the composed entity, the marginal law conditions for the outcomes of $Y$ in Equation (\ref{eq:marginal-y}) are satisfied. One also proves that, if the marginal law conditions in Equations (\ref{eq:marginal-x}) and (\ref{eq:marginal-y}) are satisfied in all coincidence measurements, then a unique isomorphism exists, which can be chosen to be the identity operator \citep{aertssozzo2014,aertssozzo2027}.

It follows from the above results that, if the marginal law conditions are violated, then one cannot find a unique isomorphism between $\mathbb{C}^{4}$ and $\mathbb{C}^{2} \otimes \mathbb{C}^{2}$ such that all measurements are product measurements with respect to this isomorphism. In this case, the violation of the CHSH inequality cannot be explained as due in the usual quantum mechanical manner, where all measurements are product measurements and only the initial pre-measurement state is entangled.\footnote{There are reasons to believe that the marginal law conditions are also violated in Bell-type tests on quantum physical entities, which indicates that entangled measurements are involved also in the physical domain. However, the violation of the marginal law conditions in these tests is not large, hence has received little theoretical attention \citep{adenierkhrennikov2007,adenierkhrennikov2016,bednorz2017,deraedt2012,kupczynski2017}.} Furthermore, if the marginal law conditions are systematically violated, as it occurs in the Bell-type test discussed in the previous section, then 4 distinct isomorphisms $I_{XY}$ exist such that the measurement ${XY}$ is a product measurement with respect to $I_{XY}$, $X=A,A'$, $Y=B,B'$. As a consequence, there is no unique isomorphism allowing to identify individual entities of a given composite entity. Finally, for a given isomorphism between $\mathbb{C}^{4}$ and $\mathbb{C}^{2} \otimes \mathbb{C}^{2}$ used to identify the individual entities that constitute a composite entity, it may occur that both the initial pre-measurement state and all measurements are entangled.

Now, the considerations above suggest the following insights.

First, the non-classical correlations that violate the CHSH inequality in Equation (\ref{chsh}) in {\it The Animal Acts} situation can be reasonably attributed to the fact that the component concepts \emph{carry meaning} and \emph{further meaning} is created in the combination process. Since the violation of the CHSH inequality indicates the presence of entanglement between the individual conceptual entities, then it is reasonable that it is the quantum feature of entanglement that \emph{theoretically captures} the meaning that is non-classically created in this case. This suggests that the initial state $p$ of the composite entity  {\it The Animal Acts} should be an entangled state.

Second, in the {\it The Animal Acts} situation, since for every $X=A,A'$, $Y=B,B'$, the coincidence measurement ${XY}$ violates the marginal law conditions of Kolmogorovian probability, also these measurements should be entangled measurements. In addition, in each measurement $XY$, all outcomes $X_iY_j$, correspond to combined concepts, though less abstract than {\it The Animal Acts}, e.g., in {\it The Cat Meows}, meaning is created with respect to {\it Cat} and {\it Meows} taken separately, which suggests that, for every $i,j=1,2$, the eigenstate $p_{X_iY_j}$ should also be an entangled state.

We are now ready to work out the specific quantum representation in Hilbert space that will be used as a model for the data in the previous section.

The composite entity {\it The Animal Acts} is associated with the complex Hilbert space $\mathbb{C}^4$. Let $(1,0,0,0)$, $(0,1,0,0)$, $(0,0,1,0)$ and $(0,0,0,1)$ be the unit vectors of the canonical ON basis of $\mathbb{C}^4$, and let us consider the isomorphism $I:\mathbb{C}^4  \longrightarrow \mathbb{C}^2 \otimes \mathbb{C}^2$, where the canonical ON basis of $\mathbb{C}^4$ coincides with the ON basis of the tensor product Hilbert space $\mathbb{C}^2 \otimes \mathbb{C}^2$ made up of the unit vectors $(1,0)\otimes (1,0)$, $(1,0)\otimes (0,1)$, $(0,1)\otimes (1,0)$ and $(0,1)\otimes (0,1)$. 

In the ON bases above, a given state $q$ of the composite entity is represented by the unit vector $|q\rangle=(ae^{i \alpha}, be^{i \beta}, ce^{i \gamma}, de^{i \delta})$, where $a,b,c,d \in \mathbb{R}$, $a^2+b^2+c^2+d^2=1$, $\alpha$, $\beta$, $\gamma$, $\delta \in \mathbb{R}$, and $\mathbb{R}$ is the real line. One easily proves that $|q\rangle$ represents a product state if and only if 
\begin{equation} \label{entanglementcondition}
ade^{i(\alpha+\delta)}-bce^{i(\beta+\gamma)}=0
\end{equation}
Otherwise, $|q\rangle$ represents an entangled state. 

Let us now come to the representation of the initial pre-measurement state $p$ of the composite entity {\it The Animal Acts}. A possible choice is to represent $p$ by the unit vector 
\begin{equation}
|p\rangle=\frac{1}{\sqrt{2}}(0,1,-1,0) \label{singlet}
\end{equation}
While alternative choices can be made,\footnote{Another possible choice would have been to represent the initial state of the composite entity by the unit vector $|\psi\rangle=\frac{|\phi\rangle}{|||\phi\rangle||}$, where $|\phi\rangle=\sum_{X,Y}|\phi_{XY}\rangle$ and $|\phi_{XY}\rangle=\sum_{i,j}\sqrt{\mu(X_iY_j)}|p_{X_iY_j}\rangle$ (see the discussion in \citet{aertsleporinisozzo2025}, Section 5).} this one is well motivated. The vector in Equation (\ref{singlet}) represents in QM the maximally entangled singlet spin state, which is rotationally invariant and therefore does not privilege any particular ON basis. This property makes it a natural candidate for representing a fully non-specific, maximally correlated state. When transferring this idea to conceptual-linguistic domains, as in the case of {\it The Animal Acts}, this entangled state corresponds to the abstract scenario of an animal producing a sound, without privileging any particular example of {\it Animal} or {\it Acts}. In other words, representing the initial state by the unit vector in Equation (\ref{singlet}) captures a situation in which the composite entity is open to all possible measurements involving any combination of animals and sounds. Furthermore, this choice allows us to concentrate as much entanglement as possible in the initial state, maximizing the potential for observing correlations.

Let us now represent the 4 measurements. For every $X=A,A'$, $Y=B,B'$, the coincidence measurement $XY$ has 4 outcomes
$X_iY_j$ and 4 corresponding eigenstates $p_{X_iY_j}$, $i,j=1,2$. Accordingly, we represent $XY$ by the spectral decomposition
defined by the ON basis of the 4 eigenvectors $|p_{X_1Y_1}\rangle$, $|p_{X_1Y_2}\rangle$, $|p_{X_2Y_1}\rangle$, and $|p_{X_2Y_2}\rangle$ of $\mathbb C^4$. One easily verifies that, if $XY$ is a product measurement, then, for every $i,j=1,2$, $|p_{X_iY_j}\rangle$ is a product vector. Hence, if at least one of these vectors is entangled, $XY$ is an entangled measurement.

Finally, considering outcome probabilities, the probability $P_{p}(X_iY_j)$ of obtaining the outcome $X_iY_j$ in a measurement of ${XY}$ on the composite entity in the state $p$ is given by Born's rule of quantum probability
\begin{equation} \label{bornrule}
P_{p}(X_iY_j)=|\langle p_{X_iY_j}|p\rangle|^2
\end{equation}
$X=A,A'$, $Y=B,B'$, $i,j=1,2$.

To obtain a quantum model for a specific test, we associate with every coincidence measurement $XY$ a \emph{contextual phase}
$\theta_{XY}\in \mathbb{R}$, which characterizes the measurement context as a whole. The eigenstates of $XY$ are then represented by vectors of the form
\begin{equation}
|p_{X_iY_j}\rangle=(a_{ij}, b_{ij}, c_{ij}e^{i\theta_{XY}}, d_{ij}) \label{eigenvectors}
\end{equation}
where $a_{ij}, b_{ij}, c_{ij}, d_{ij}\in \mathbb{R}$ and $\theta_{XY}$ is the contextual phase.

The unknown quantities of the model are the coefficients $a_{ij}$, $b_{ij}$, $c_{ij}$, $d_{ij}$ and the contextual phase
$\theta_{XY}$.

For a given measurement $XY$, $X=A,A'$, $Y=B,B'$, the eigenvectors must satisfy three sets of conditions.

First, each eigenvector must be normalized, i.e.
\begin{equation} \label{entanglementnormalization}
a_{ij}^{2}+b_{ij}^{2}+c_{ij}^{2}+d_{ij}^{2}=1
\end{equation}
$i,j=1,2$.

Second, the eigenvectors must be mutually orthogonal, i.e.
\begin{equation} \label{orthogonalitynumerical}
\langle p_{X_iY_j}|p_{X_kY_l}\rangle=\delta_{ik}\delta_{jl}
\end{equation}
$i,j,k,l=1,2$.

Third, the empirical probabilities must be reproduced by Born's rule, i.e.
\begin{equation} \label{probability}
P_p(X_iY_j)=|\langle p_{X_iY_j}|p\rangle|^{2}=\mu(X_iY_j)
\end{equation}
$i,j=1,2$.

Using Equation (\ref{singlet}), Equation (\ref{probability}) becomes
\begin{equation} \label{bornnumerical}
\mu(X_iY_j)=\frac12\left|b_{ij}-c_{ij}e^{-i\theta_{XY}}\right|^{2}
\end{equation}

For every eigenvector $|p_{X_iY_j}\rangle$, we also calculate its \emph{concurrence}
\begin{equation}
C(p_{X_iY_j})=2\left|a_{ij}d_{ij}-b_{ij}c_{ij}e^{i\theta_{XY}}\right|
\label{concurrencenumerical}
\end{equation}
which measures the \emph{degree of entanglement} of the corresponding eigenstate. The concurrence is zero for a product state, while it is equal to unity for a maximally entangled state, which is compatible with Equation (\ref{entanglementcondition})  \citep{horodecki2009,wootters1998}.

We now apply the framework above to the information retrieval test on {\it The Animal Acts} (in Italian), described in the previous section.

The quantum model below refers to the corpus Italian Web 2020 and to the Italian-language test in Table \ref{entanglementtab5}. We stress, however, that the model can be successfully applied to the data on the other two corpora \citep{aertssozzo2027}. The model is constructed by solving Equations (\ref{entanglementnormalization}), (\ref{orthogonalitynumerical}) and (\ref{bornnumerical}).

The quantum modelling of the data on {\it The Animal Acts} suggests a relationship between the degree of entanglement of the eigenstates and the semantic representativeness of the corresponding examples with respect to the global meaning of the conceptual combination.
Indeed, the eigenstates corresponding to examples whose meaning is closer to the global meaning context provided by {\it The Animal Acts} are represented by the most entangled states, namely, the eigenstates corresponding to {\it The Dog Barks} in the measurement $AB$, {\it The Wolf Howls} in the measurement $AB'$, {\it The Rooster Sings} ($C(p_{A'_1B_1})=0.91$, a nearly maximally entangled state) in the measurement $A'B$, and {\it The Cat Meows} ($C(p_{A'_2B'_2})=0.99$, a nearly maximally entangled state) in the measurement $A'B'$. Conversely, the eigenstates corresponding to examples which are farther from the global meaning context provided by {\it The Animal Acts} are represented by the least entangled states, namely, the eigenstates corresponding to {\it The Wolf Sings} and {\it The Wolf Barks} in the measurement $AB$, {\it The Wolf Meows} ($C(p_{A_2B'_2})=0.01$, a nearly product state) in the measurement $AB'$, {\it The Rooster Barks} in the measurement $A'B$, and {\it The Rooster Meows} in the measurement $A'B'$. 

We report the complete set of eigenvectors in the following.

Coincidence measurement $AB$:
\begin{eqnarray}
|p_{A_1B_1}\rangle &=&(-0.14,-0.68,0.41e^{i 182.82^{\circ}},0.59) \\
|p_{A_1B_2}\rangle &=&(0.12,-0.64,-0.72e^{i 182.82^{\circ}},-0.21) \\
|p_{A_2B_1}\rangle &=&(-0.17,-0.34,0.50e^{i 182.82^{\circ}},-0.78)\\
|p_{A_2B_2}\rangle &=&(0.97,-0.08,0.24e^{i 182.82^{\circ}},-0.02)
\end{eqnarray}

Coincidence measurement $AB'$:
\begin{eqnarray}
|p_{A_1B'_1}\rangle &=&(-0.04,-0.47,0.86e^{i 93.21^{\circ}},-0.21)\\
|p_{A_1B'_2}\rangle &=&(0.00,0.16,-0.15e^{i 93.21^{\circ}},-0.98) \\
|p_{A_2B'_1}\rangle &=&(0.00,0.87,0.49e^{i 93.21^{\circ}},0.06)\\
|p_{A_2B'_2}\rangle &=&(0.99,-0.02,0.03e^{i 93.21^{\circ}},-0.01)
\end{eqnarray}

Coincidence measurement $A'B$:
\begin{eqnarray}
|p_{A'_1B_1}\rangle &=&(-0.13,0.72,0.66e^{i 178.59^{\circ}},0.17) \\
|p_{A'_1B_2}\rangle &=&(-0.51,-0.51,0.55e^{i 178.59^{\circ}},-0.43)  \\
|p_{A'_2B_1}\rangle &=&(-0.85,0.21,-0.44e^{i 178.59^{\circ}},0.20) \\
|p_{A'_2B_2}\rangle &=&(0.03,0.43,-0.24e^{i 178.59^{\circ}},-0.87)
\end{eqnarray}

Coincidence measurement $A'B'$:
\begin{eqnarray}
|p_{A'_1B'_1}\rangle &=&(0.73,-0.49,0.46e^{i 181.41^{\circ}},0.09) \\
|p_{A'_1B'_2}\rangle &=&(0.16,0.04,-0.04e^{i 181.41^{\circ}},-0.98)  \\
|p_{A'_2B'_1}\rangle &=&(-0.66,-0.58,0.45e^{i 181.41^{\circ}},-0.15)\\
|p_{A'_2B'_2}\rangle &=&(-0.04,0.65,0.76e^{i 181.41^{\circ}},-0.01)
\end{eqnarray}

One can verify that all 4 coincidence measurements are entangled with respect to the fixed isomorphism $I$, as their corresponding self-adjoint operators cannot be written as tensor products of two self-adjoint operators on $\mathbb C^2$. This concludes the construction of a quantum model for the Bell-type information retrieval test on {\it The Animal Acts}.

\section{Entanglement as a Phenomenon of Contextual Updating}\label{sec:entanglement-contextual-updating}
We conclude the study of entanglement in language by offering some considerations on the quantum-theoretic framework and the associated modelling developed in the previous section. These reflections on the origin of entanglement in conceptual-linguistic domains allow us to propose an \emph{explanatory hypothesis} regarding the emergence and nature of entanglement, providing a foundational perspective for that theoretical framework \citep{aertsarguellesbeltrangerientesozzo2023a,aertsgerienteleporinisozzo2025,aertsleporinisozzo2025}. Importantly, the considerations presented here are independent of the specific domain, cognitive or physical, in which entanglement manifests. Consequently, the findings reported here clarify the conceptual underpinnings of entanglement in cognition and may offer novel insights into the fundamental nature of entanglement in physics \citep{aertssozzo2027}.

First, we have explicitly constructed a quantum mathematical model in Hilbert space that captures the observed violation of the CHSH inequality in the modified information retrieval test on the Italian translation \textit{L'Animale fa un Verso} of \textit{The Animal Acts}, providing evidence of quantum entanglement in conceptual combinations. Remarkably, the individual conceptual entities \textit{Animal} and \textit{Acts} do not merely coexist when forming the composite entity {\it The Animal Acts}: they become genuinely entangled. This entanglement arises because both component concepts carry meaning, while the composite entity itself possesses a distinct, emergent meaning. Crucially, the meaning of \textit{The Animal Acts} cannot be reduced to, or reconstructed from, the separate meanings of {\it Animal} and {\it Acts} as classical compositional semantics would prescribe. In other words, the formation of the composite concept entails a creative interplay of meanings, revealing a non-classical, entangled structure at the very heart of cognition, a structure that classical theories cannot account for.

Second, we have observed that, in the quantum representation of {\it The Animal Acts} situation, not only is the initial state of the composite entity entangled, but all coincidence measurements themselves are entangled too. This result is consistent with the violation of the marginal law conditions of Kolmogorovian probability in the empirical test, which prevents all the entanglement from being concentrated in the state of the composite entity. As discussed in the original theoretical analysis, the violation of the marginal law conditions should not be conflated with physical signaling.

Third, in all coincidence measurements, most of the eigenstates are themselves entangled. This is because, in each coincidence measurement, each possible outcome corresponds itself to a combination of concepts. For example, \textit{The Cat Meows} is itself a composition of the concepts \textit{Cat} and \textit{Meows}, making it natural to expect that a non-classical mechanism of meaning attribution, analogous to that observed in \textit{The Animal Acts}, is at play.

Fourth, in each coincidence measurement, some eigenstates, which are the final states at the end of the measurement, exhibit a higher degree of entanglement than others. In the present model, the pattern is interpreted by relating the degree of entanglement to meaning attribution: outcomes that are more representative of the overall meaning of the combination tend to have higher concurrence and higher empirical probabilities. In particular, in the test studied here, the eigenstates corresponding to \textit{The Dog Barks}, \textit{The Wolf Howls}, \textit{The Rooster Sings} and \textit{The Cat Meows} are represented by the most entangled states in their respective coincidence measurements, as discussed in Section 3. By contrast, examples such as \textit{The Wolf Meows} and \textit{The Rooster Meows}, associated with very small or vanishing occurrence probabilities in the Italian corpora, are represented by eigenstates with a much lower degree of entanglement, close to product states. The difference can be interpreted in terms of the meaning attributed to these combinations relative to the global meaning context provided by \textit{The Animal Acts}.

Fifth, the modified information retrieval test exhibits violations of the CHSH inequality, and the values in the three corpora oscillate around Tsirel'son's bound. In particular, the value for CORIS/CODIS exceeds that bound, while the values for PAIS\`A and Italian Web 2020 do not. Tsirel'son's bound is traditionally considered the theoretical limit for representing, in Hilbert space, the statistical correlations observed in Bell-type tests under the assumption that all entanglement is concentrated in the state of the composite entity and that only product measurements are performed. The observed violations beyond this bound can be represented because the coincidence measurements themselves are entangled rather than product measurements. Once entangled measurements are admitted, a Hilbert space representation remains valid even in the presence of Bell-type tests whose violations exceed Tsirel'son's bound.

We now examine more closely the mechanism of meaning attribution to concepts and its relationship with quantum entanglement. The appearance of entanglement in \textit{The Animal Acts} stems from the fact that meaning is attributed directly to the combination \textit{The Animal Acts} as a holistic entity, rather than by first assigning meaning separately to \textit{Animal} and \textit{Acts} and then combining them according to the rules of a classical compositional semantics. A concept carries its own meaning, and a second concept also carries its own meaning, yet the combination of the two does not merely result from adding or merging their individual meanings. Instead, the combined concept possesses a novel, emergent meaning that cannot be reduced to its parts. This emergent meaning arises in a complex and contextual manner, where the broader conceptual context plays a fundamental role.

The above is even more evident if one considers an entire text produced by human language and its meaning relationship with the words (concepts) composing it. Each time a word (concept) is added to a text, one can speak of an \emph{updating of contextuality}, and this updating continues to occur until the end of the text that contains all the words. This mechanism of \emph{contextual updating} to attribute meaning has to be carried by an entangled state, because this is exactly how entangled states are formed in the tensor product of Hilbert spaces. In other words, it is these entangled states that accomplish the contextual updating in the mathematical formalism of QM. The deep structural similarities between physical and cognitive domains suggest that the mechanism of contextual updating could also explain, better than the ``spooky action at-a-distance'' mechanism, how entanglement is produced in physics.

To clarify what we mean by contextual updating, let us return once more to \textit{The Animal Acts}, while bearing in mind that the phenomenon itself is independent of the particular concepts being combined. The concept \textit{Animal} can be understood as an abstraction over all possible animals, and the concept \textit{Acts} as an abstraction over all possible sounds produced by animals. Yet, people do not build the meaning of \textit{The Animal Acts} by separately considering these abstractions and then combining them in a mechanical way. Instead, they directly activate abstractions of animals engaged in specific acts, and this activation proceeds in a coherent manner that is naturally represented by a superposed, more precisely, entangled, state. This is exactly what we have identified above as the mechanism of contextual updating.

We will see in the next sections that contextual updating plays a fundamental role also in the appearance of Bose--Einstein statistics in language.

\section{Bose--Einstein Indistinguishability in Language: Evidence from Italian Corpora}\label{sec:italian-bose-einstein}

In this section, we present the results and analysis of a theoretical and empirical study on literary texts drawn from corpora of documents in the Italian language \citep{aertsarguellesbeltransassolisozzo2025b}. We concentrate on the text ``Senilit\`a'' (``As a Man Grows Older''), by Italo Svevo (1898), which is publicly available in the literary corpus BibIt. The text also provides the case study for the effect of word randomization that we will analyse later in this section. The same theoretical framework was originally applied to other texts of both English and Italian languages \citep{aertsbeltran2020,aertsbeltran2022b,aertsarguellesbeltransassolisozzo2025b}.

The corpus BibIt is a digital library of texts representative of the Italian cultural and literary tradition, from the Middle Ages to the twentieth century. Developed within the ``Biblioteca Italiana'' project and managed at Sapienza University of Rome, it contains a large collection of literary works in full-text digital editions, covering different periods and genres of Italian literature. The texts are freely accessible online and encoded in XML according to the Text Encoding Initiative (TEI) standards.\footnote{The corpus BibIt can be consulted at \url{https://www.bibliotecaitaliana.it/}}

We now recall the general framework for word distributions in texts, referring to the general realistic-operational perspective on human cognition developed in \citet{aertssozzo2027}. A \emph{text} ${\cal T}$ is an \emph{entity of meaning} made up of the concepts corresponding to all the words that appear in it. A \emph{word} is a name, or label, for a \emph{concept}, and we describe the word-concept entities by means of \emph{cognitons}. Consider a text ${\cal T}$ made up of $N$ words, of which $n\leq N$ are different from each other. We denote the different words, ordered according to their decreasing \emph{number of appearance}, by $w_1,w_2,\ldots,w_n$, and assign to the word $w_i$ the \emph{energy level}
\begin{equation}\label{sec5-energy-level}
E_i=i-1
\end{equation}
$i\in\{1,2,\ldots,n\}$. The most frequent word is assigned the \emph{ground energy level} $E_1=0$. Let $N(E_i)$ be the number of appearance of $w_i$. The \emph{total number of words} and the \emph{total energy} are thus
\begin{equation}\label{sec5-total-number}
N=\sum_{i=1}^{n}N(E_i)
\end{equation}
\begin{equation}\label{sec5-total-energy}
E=\sum_{i=1}^{n}E_iN(E_i)=\sum_{i=1}^{n}(i-1)N(E_i)
\end{equation}

We refer to the distinct states associated with different words as \emph{lexical micro-states}. Identical words are indistinguishable, whereas non-identical words are distinguishable in this framework. This distinction concerns the lexical micro-states associated with different words, without implying that individual occurrences of the same word are distinguishable.\footnote{In the standard formulation of QM, the exchange symmetry postulate requires identical bosons to be described by symmetric states, independently of the  micro-states they occupy \citep{dieks2020,diekslubberdink2020,huang1987}. In experimental practice, however, identical bosons, such as photons, can be \emph{operationally distinguished} through physical properties, including their frequencies or sources. Two-photon interference experiments illustrate how the availability of distinguishing information affects the observed interference phenomena \citep{hongoumandel1987,patel2010}.} For a medium- or large-size text, we can consider ${\cal T}$ as an \emph{ideal gas of cognitons in statistical equilibrium}, with fixed $N$ and $E$. Here, statistical equilibrium refers to the distribution of cognitons among lexical micro-states, subject to the global constraints imposed by $N$ and $E$.

We compare the observed occupation numbers with the \emph{Bose--Einstein distribution} \citep{eisbergresnick1985,huang1987}
\begin{equation}\label{sec5-boseeinsteindistribution}
N_{BE}(E_i)=\frac{1}{Ae^{\frac{E_i}{B}}-1}
\end{equation}
and the \emph{Maxwell--Boltzmann distribution}
\begin{equation}\label{sec5-maxwellboltzmanndistribution}
N_{MB}(E_i)=\frac{1}{Ce^{\frac{E_i}{D}}}
\end{equation}
where the parameters $A,B$ and $C,D$ are determined by imposing the constraints in Equations~(\ref{sec5-total-number}) and (\ref{sec5-total-energy}).

\begin{figure}
\centering
\includegraphics[width=0.88\linewidth]{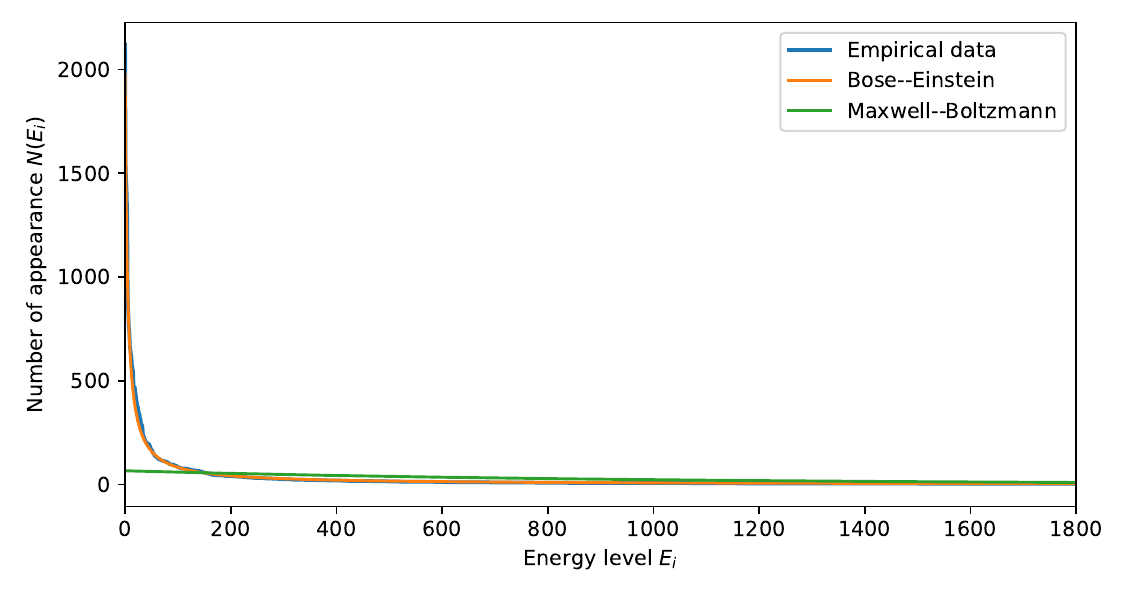}
\caption{We report the numbers of appearance $N(E_i)$ of the words in ``Senilit\`a'', ranked from lowest energy level to highest energy level, together with their Bose--Einstein and Maxwell--Boltzmann distribution models. The figure shows the low-energy part of the distribution, where the difference between the two models is most pronounced.}\label{fig:senilita-occupations}
\end{figure}

\begin{figure}
\centering
\includegraphics[width=0.88\linewidth]{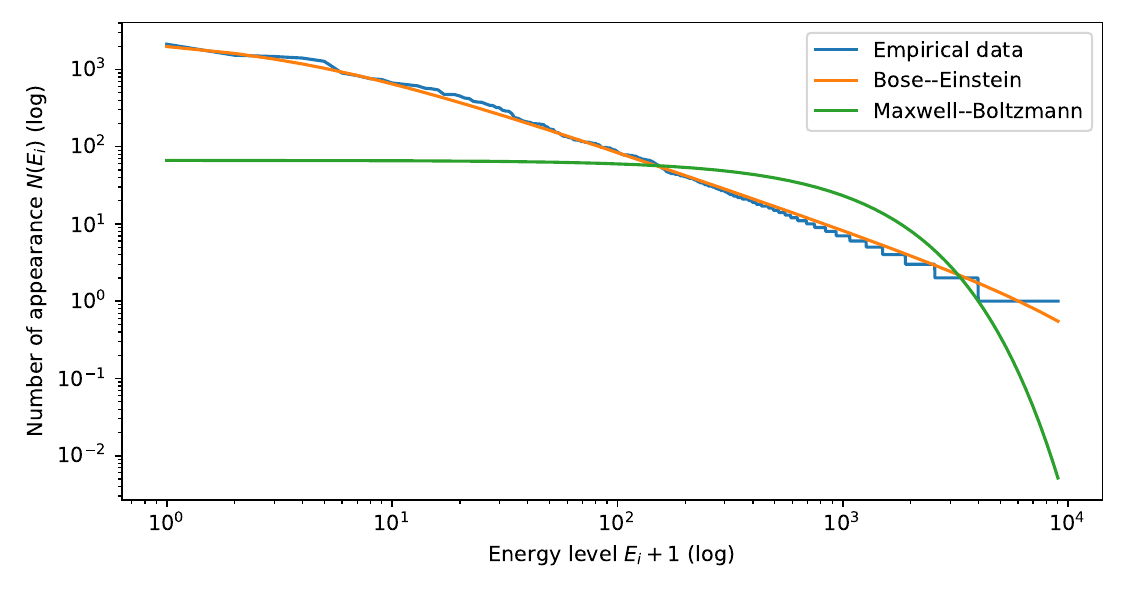}
\caption{We report the $\log/\log$ graphs of the numbers of appearance of words in ``Senilit\`a'' and their Bose--Einstein and Maxwell--Boltzmann distribution models, over all energy levels.}\label{fig:senilita-loglog}
\end{figure}

The text ``Senilit\`a'' contains $n=9,024$ different words and $N=63,339$ words in total. The corresponding total energy is $E=60,296,678$. The most frequent word is {\it Di} (which corresponds to the English preposition {\it Of}), with $N(E_1)=2,120$. The Bose--Einstein distribution parameters are $A=1.0005$ and $B=8,713.51$, while the Maxwell--Boltzmann distribution parameters are $C=0.0151$ and $D=953.17$ \citep{aertsarguellesbeltransassolisozzo2025b}. Figures~\ref{fig:senilita-occupations} and \ref{fig:senilita-loglog} compare the empirical numbers of appearance with the two distributions.

Comparing the empirical distribution with the Bose--Einstein and Maxwell--Boltzmann distribution models, we get a root mean square error (RMSE) of $5.36$ and $45.34$, respectively. We can thus conclude that the Bose--Einstein distribution provides a very good theoretical model of the empirical data, whereas large deviations are observed from the Maxwell--Boltzmann distribution. In the present framework, the appearance of this boson-type quantum statistics is related to both \emph{indistinguishability} and the violation of \emph{statistical independence}. Identical words correspond to the same micro-state of the cogniton, and exchanging two appearances of the same word does not change the overall meaning of a text. Different words, on the other hand, generally correspond to different micro-states. Their frequencies are not statistically independent, since the probability of a word appearing in a continuation of a text is influenced by the overall meaning carried by that text. This is the conceptual-linguistic analogue of the tendency of bosons to \emph{clump}, or \emph{cluster}, together in the same micro-states.

Let us now investigate how the introduction of \emph{randomness} may affect the statistical distribution of words. The underlying idea is to partially remove the meaning of a text and check whether and how this removal impacts the statistical distribution of its words \citep{aertsarguellesbeltransassolisozzo2025b}. We call the position occupied by a word in the original text a \emph{placeholder}. The text ``Senilit\`a'' contains $N=63,339$ placeholders. Using publicly available online tools,\footnote{In the original study, we used the tools offered by the website \url{www.random.org}} one can change the relative frequencies with which different words occupy the available placeholders, generating a \emph{randomized text} with the same number $n=9,024$ of different words and the same total number $N=63,339$ of words, but with different numbers of appearance $N(E_i)$.

\begin{figure}
\centering
\includegraphics[width=\linewidth]{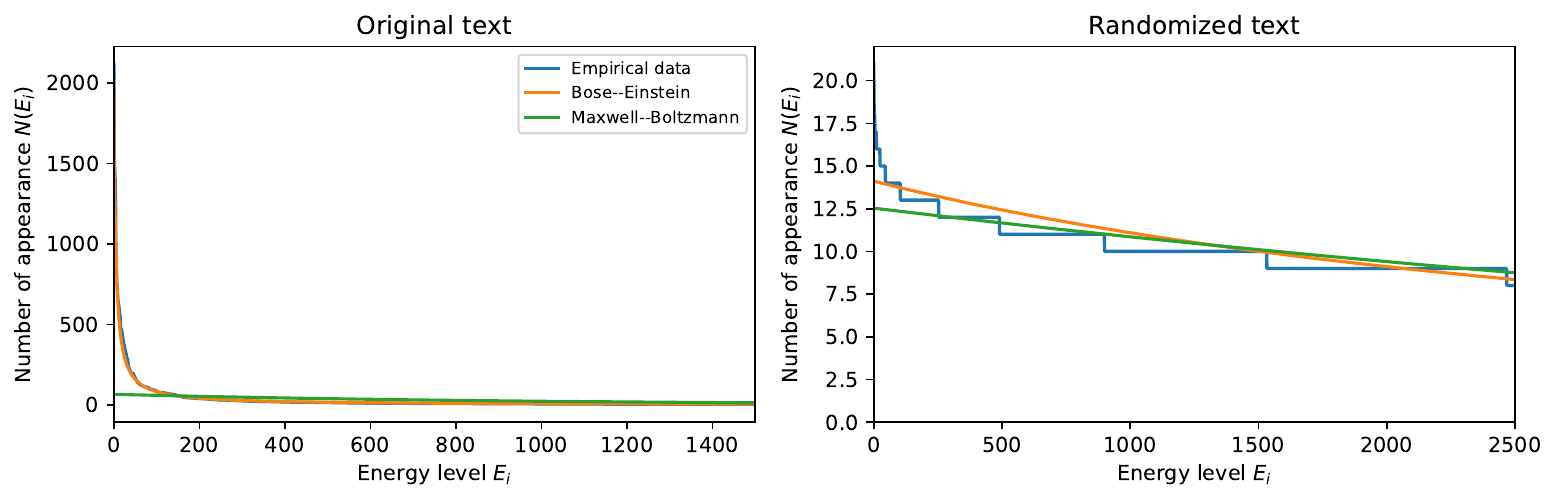}
\caption{Numbers of appearance $N(E_i)$ in the original and randomized versions of ``Senilit\`a'', with their Bose--Einstein and Maxwell--Boltzmann distribution models. Both panels are calculated from the corresponding word-frequency datasets; the horizontal ranges differ to make the empirical occupation numbers visible.}\label{fig:senilita-original-randomized}
\end{figure}

The most frequent word of the randomized text has a number of appearance equal to $21$, instead of $2,120$ in the original text. The energy levels are assigned afresh according to the decreasing numbers of appearance in each version; the comparison is therefore between ranked occupation distributions, not between the same lexical item at an unchanged rank. The total energy has increased from $60,296,678$ to $225,613,236$. Figure~\ref{fig:senilita-original-randomized} compares the observed occupation numbers and the Bose--Einstein and Maxwell--Boltzmann distribution models for the original and randomized texts, using the corresponding empirical datasets \citep{aertsarguellesbeltransassolisozzo2025b}. The Bose--Einstein distribution still provides a good fit to the randomized data, but the Maxwell--Boltzmann distribution now performs slightly better, with an RMSE of 0.63 compared to 0.73 for Bose--Einstein.

In the Bose--Einstein framework, the \emph{chemical potential} $\mu$ is a parameter that controls the occupation of the available energy levels, while the \emph{fugacity} $f$ is a related dimensionless quantity. In the present parametrization, these quantities are defined by $\mu=-B\ln A$ and $f=e^{\mu/B}=1/A$, respectively. These quantities characterize the statistical distribution of cognitons among the lexical micro-states and allow us to compare the original and randomized versions of the text.

\begin{table}
\centering\small
\caption{Total energy $E$, fugacity $f=1/A$, and chemical potential $\mu=-B\ln A$ for the original and randomized versions of ``Senilit\`a''. The values are taken from the original empirical study \citep{aertsarguellesbeltransassolisozzo2025b}.}\label{tab:senilita-randomization}
\begin{tabular}{lrrr}
\hline
Text & $E$ & $f$ & $\mu$ \\
\hline
Original & 60,296,678 & 0.9995 & $-4.4073$ \\
Randomized & 225,613,236 & 0.9338 & $-3,829.26$ \\
\hline
\end{tabular}
\end{table}

The change of the chemical potential is mainly due to the increase of $B$ from $8,713.51$ to $55,935.53$. In statistical mechanics, $B$ corresponds to temperature expressed in energy units ($k_BT$, where $k_B$ is Boltzmann's constant and $T$ is the temperature). In the present linguistic framework, its increase can be interpreted as a possible conceptual-linguistic analogue of an increase in temperature. The original study also interprets the modification of occupation numbers as a \emph{word excitation process} \citep{aertsarguellesbeltransassolisozzo2025b}. In cognitive terms, this process corresponds to a redistribution of cognitons among lexical micro-states, with a reduced concentration in the lowest energy levels and a greater occupation of higher energy levels.

Meaning has not been entirely removed from the randomized text, since each word still has its own meaning, but the overall \emph{coherence} of the text has been partially disrupted. The changes in the occupation numbers, and the resulting improvement of the Maxwell--Boltzmann approximation, suggest that the statistical organization of words is sensitive to the meaningful relations that characterize a text as a whole. In this perspective, the differences between the original and randomized texts in the frequencies of individual words reflect a change in the global organization of meaning. This provides a natural connection with the dynamics of meaning, which will be considered in the final section of the article.

\section{A Quantum Model of Bose--Einstein Indistinguishability}\label{sec:quantum-bose-einstein}

We now provide a quantum-theoretic representation of the Bose--Einstein statistics identified in the previous section. We adapt the second quantization model of a \emph{Bose gas of cognitons} to the linguistic example considered here, using the standard framework of quantum statistical mechanics and many-body physics \citep{coleman2015,eisbergresnick1985,huang1987}. The main purpose is to account for the occupation numbers of the lexical micro-states and to make explicit the quantum structure underlying the distribution in Equation~(\ref{sec5-boseeinsteindistribution}). The thermodynamic parameters introduced below characterize the statistical distribution of cognitons among the lexical micro-states. Their relation to the semantic properties of the text as a whole will be discussed in the final section.

Let $\mathscr H_1$ be the Hilbert space of a single cogniton. We associate the $n$ micro-states $p_i$ introduced in the previous section with ON unit vectors $|i\rangle\in\mathscr H_1$, so that $\langle i|j\rangle=\delta_{ij}$. The single-cogniton Hamiltonian operator $\hat h$ is defined by
\begin{equation}\label{eq:sec6-single-hamiltonian}
\hat h|i\rangle=E_i|i\rangle 
\end{equation}
where $E_i=i-1$. Thus, the micro-state $p_i$ is associated with the word $w_i$, and its energy eigenvalue is the rank energy introduced in Equation~(\ref{sec5-energy-level}).

In the second quantization representation \citep{coleman2015}, for each micro-state $p_i$, we introduce a creation operator $\hat a_i^\dagger$ and an annihilation operator $\hat a_i$, which satisfy the canonical commutation relations
\begin{align}
[\hat a_i,\hat a_j^\dagger] &= \delta_{ij}
\label{eq:sec6-CCR1} \\
[\hat a_i,\hat a_j] &= [\hat a_i^\dagger,\hat a_j^\dagger] = 0
\label{eq:sec6-CCR2}
\end{align}
In particular, $\hat a_i^\dagger\hat a_j^\dagger=\hat a_j^\dagger\hat a_i^\dagger$: the order of creation of two cognitons does not distinguish them, while the micro-states $p_i$ and $p_j$ themselves remain distinct for $i\ne j$. This distinction is important for the interpretation of Bose--Einstein indistinguishability in language.

Denoting the vacuum vector by $|0\rangle$, the occupation number state vectors are
\begin{equation}\label{eq:sec6-numberstates}
|n_1,\ldots,n_n\rangle
=\prod_{i=1}^{n}\frac{(\hat a_i^\dagger)^{n_i}}{\sqrt{n_i!}}|0\rangle
\end{equation}
with $n_i=0,1,2,\ldots$ The bosonic Fock space is
\begin{equation}\label{eq:sec6-fock}
\mathscr F_B(\mathscr H_1)
=\bigoplus_{N=0}^{\infty}\operatorname{Sym}(\mathscr H_1^{\otimes N})
\end{equation}
where $\operatorname{Sym}(\mathscr H_1^{\otimes N})$ denotes the symmetric subspace for $N$ cognitons. A completed text has a fixed total number $N$ of word occurrences and may be represented in a definite-$N$ sector. The full Fock space also accommodates variable numbers of cognitons, as required by the grand-canonical representation below.

We define the occupation number operator $\hat n_i=\hat a_i^\dagger\hat a_i$, the total number operator $\hat N$ and the Hamiltonian operator $\hat H$ of the non-interacting \emph{lexical Bose gas} by
\begin{align}
\hat N & =\sum_{i=1}^{n}\hat n_i \label{eq:sec6-operators1} \\
\hat H & =\sum_{i=1}^{n}E_i\hat n_i \label{eq:sec6-operators2}
\end{align}
The empirical number of appearance $N(E_i)$ is compared with the expectation value $\langle\hat n_i\rangle$ of the corresponding occupation number operator, rather than with a labeling of individual word occurrences.

To derive the mean occupations, we consider the \emph{grand-canonical state} of the lexical Bose gas, represented by the density operator
\begin{equation}\label{eq:sec6-rho}
\hat\rho_{\mathrm{lex}}
=\frac{1}{\mathcal Z}\exp[-\beta(\hat H-\mu\hat N)]
\end{equation}
where $\beta=\frac{1}{k_BT}$, $\mu$ is the chemical potential, and $\mathcal Z$ the grand partition function. Since the ground energy is $E_1=0$, convergence requires $\mu<0$. For non-interacting cognitons occupying the different micro-states, the grand partition function factorizes as
\begin{equation}\label{eq:sec6-partition}
\mathcal Z
=\operatorname{Tr}\!\left(e^{-\beta(\hat H-\mu\hat N)}\right)
=\prod_{i=1}^{n}\frac{1}{1-e^{-\beta(E_i-\mu)}}
\end{equation}
Consequently, the mean occupation of the micro-state $p_i$ is
\begin{equation}\label{eq:sec6-meanoccupation}
\langle\hat n_i\rangle_{\hat\rho_{\mathrm{lex}}}
=\frac{1}{e^{\beta(E_i-\mu)}-1}
\end{equation}
Comparing Equation~(\ref{eq:sec6-meanoccupation}) with the Bose--Einstein distribution in Equation~(\ref{sec5-boseeinsteindistribution}) gives $B=k_BT$, $A=e^{-\mu/B}$, $\mu=-B\ln A$, and $f=e^{\beta\mu}=\frac{1}{A}$, where $f$ is the fugacity of the gas. Hence,
\begin{equation}\label{eq:sec6-reproduce}
\langle\hat n_i\rangle_{\hat\rho_{\mathrm{lex}}}
=\frac{1}{Ae^{E_i/B}-1}=N_{BE}(E_i)
\end{equation}
Thus, the quantum model reproduces the fitted distribution of occupation numbers. In particular, the parameters $A$ and $B$ extracted from the text ``Senilit\`a'' in the previous section have the same chemical potential and thermal energy interpretation as in the general second quantization model. Here the lexical energies $E_i=i-1$ are rank energies, so $B$ defines a thermal energy \emph{scale} in those units.

The fitted quantities also specify the mean total number of cognitons and mean internal energy of the lexical gas,
\begin{align}
\langle\hat N\rangle & =\sum_{i=1}^{n}\frac{1}{Ae^{E_i/B}-1}=N \label{eq:sec6-constraints1} \\
U=\langle\hat H\rangle & =\sum_{i=1}^{n}\frac{E_i}{Ae^{E_i/B}-1}=E \label{eq:sec6-constraints2}
\end{align}
where the equalities to the empirical totals hold for parameters determined by the constraints on $N$ and $E$. The grand-canonical state provides a representation of the mean occupations of the completed text, rather than asserting that the word count of that completed text fluctuates.

The grand-canonical density operator $\hat\rho_{\mathrm{lex}}$ generally represents a statistical mixture. Its \emph{von Neumann entropy} can be expressed in terms of the mean occupation numbers $\bar n_i=\langle\hat n_i\rangle_{\hat\rho_{\mathrm{lex}}}$ as
\begin{equation}\label{eq:sec6-entropy}
S_{\mathrm{vN}}(\hat\rho_{\mathrm{lex}})
=-\operatorname{Tr}(\hat\rho_{\mathrm{lex}}\ln\hat\rho_{\mathrm{lex}})
=\sum_{i=1}^{n}\left[(1+\bar n_i)\ln(1+\bar n_i)-\bar n_i\ln\bar n_i\right]
\end{equation}
The associated thermodynamic entropy is $S_{\mathrm{th}}=k_B S_{\mathrm{vN}}(\hat\rho_{\mathrm{lex}})$. This entropy characterizes the statistical state of the gas of cognitons, as represented by the grand-canonical density operator $\hat\rho_{\mathrm{lex}}$. As anticipated at the beginning of this section, its relation to the semantic coherence of the text as a whole will be discussed in the next section.

Finally, the expression of the Bose--Einstein distribution clarifies the occupation regimes. In the dilute limit $A\gg1$, it approaches the Maxwell--Boltzmann form,
\begin{equation}\label{eq:sec6-dilute}
N_{BE}(E_i)\simeq A^{-1}e^{-E_i/B}
\end{equation}
Conversely, as $A\to1^+$, the ground state occupation $\bar n_1=(A-1)^{-1}$ becomes large. For the finite lexical Bose gas this is a concentration in the lowest energy micro-state, not by itself evidence of a thermodynamic phase transition. In particular, the larger value of $A$ in the randomized version of ``Senilit\`a'' is consistent with the increased importance of the Maxwell--Boltzmann distribution observed at the end of the previous section.

Hence, the second quantization construction supplies a quantum representation of the observed Bose--Einstein occupations, while leaving open the explanatory question of \emph{why} a meaningful text should display such a distribution. This question, and its relation to the updating of meaning during the composition of a text, will be addressed in the final section of the article.

\section{Bose--Einstein Statistics as a Consequence of Contextual Updating}\label{sec:bose-contextual-updating}

We now formulate an explanatory hypothesis that connects meaning with the emergence of quantum statistics in conceptual-linguistic domains \citep{aertsbeltran2020,aertsbeltran2022b,aertsarguellesbeltransassolisozzo2025a,aertsarguellesbeltransassolisozzo2025b}. This hypothesis naturally aligns with the interpretation of entanglement as a phenomenon of contextual updating. As we have seen with regard to conceptual entanglement, the way in which meaning is attributed in the combination, or composition, of two concepts closely resembles the formation of entanglement in the composition, or combination, of two physical entities, because a phenomenon of contextual updating occurs in both cases.

As we have seen earlier in the article, the combination of two words, and their corresponding concepts, gives rise to \emph{specific meaning} through a \emph{contextual interpretation}, which is more subtle than the simple rules of classical compositional semantics. Thus, \emph{The Animal Acts} activates a contextual whole within which its component concepts are re-specified. This is even more evident if we consider \emph{White Lie}, which means neither a literally white lie nor a lie about purity, but a harmless or trivial lie intended to avoid hurting someone's feelings. We now consider how this same mechanism extends from such simple combinations to an entire piece of text.

The same mechanism operates when a word is added to an entire piece of text. Each addition produces an \emph{updating of meaning} influenced by the meaning of the whole context, and this contextual updating continues until the text is finalized. In the quantum-theoretic framework, the conceptual entities corresponding to the words are associated with Hilbert spaces, and their composition with a tensor product Hilbert space. The superposition principle makes it possible for entangled states to form. It is exactly these states that accomplish contextual updating in the quantum formalism. In the writing process, the author typically aims to produce a coherent text capable of communicating an intended meaning. Within our explanatory hypothesis, the resulting meaningful whole is understood as the preparation of a \emph{pure entangled state}, whose von Neumann entropy is zero for the overall pure state, although reduced states of its components can have non-zero entropy. The words, or the conceptual entities corresponding to them, become entangled or, better, \emph{collaborate}, thereby reducing the overall uncertainty of the text.

More specifically, this collaborative dynamics provides an explanation for the violation of \emph{statistical independence} associated, in our interpretation, with the occurrence of Bose--Einstein statistics. \emph{Indistinguishability} concerns the identity of the cognitons occupying a given lexical micro-state, whereas statistical independence concerns how their occurrences are distributed; one property alone does not mathematically imply the other. Identical words, that is, cognitons occupying the same lexical micro-state, tend to \emph{clump}, or \emph{cluster}, together. Their numbers of appearance are not determined independently of the other words: the meaning of the whole text influences which words are selected and how often they are used. Thus, the statistical correlations reflected in the occupation numbers arise, in our hypothesis, from the dynamics of meaning formation and the contextual interactions through which words collectively contribute to a coherent text. This is the proposed origin of Bose--Einstein statistics in language. Moreover, we have good reasons to believe that contextual updating also plays a fundamental role in the emergence of Bose--Einstein statistics in physics, as discussed in \citet{aertsarguellesbeltransassolisozzo2025b}.

It is important to distinguish at this stage the two levels of the description that we have adopted in the last two sections. The pure entangled state invoked in the preceding explanation refers to the \emph{overall textual entity} and its coherence of meaning. By contrast, the grand-canonical density operator $\hat\rho_{\mathrm{lex}}$ introduced in the previous section generally represents a mixed state and describes the statistical distribution of cognitons among the lexical micro-states. Its von Neumann entropy in Equation~(\ref{eq:sec6-entropy}) should not be identified with the entropy of the hypothesized pure state of the text as a meaningful whole. The second quantization model accounts for the observed occupation distribution, while contextual updating is proposed as the underlying dynamics responsible for the emergence of this statistical organization.

The word randomization study of ``Senilit\`a'' reported earlier in this article provides a further perspective on this explanation. Although the words retain meaning individually, modifying their numbers of appearance partially disrupts the overall coherence of the text. The increased competitiveness of Maxwell--Boltzmann statistics in the randomized distribution is consistent, within our explanatory hypothesis, with a weaker collective organization of the cognitons, without implying that all meaning or all Bose--Einstein behaviour disappears.

As in the original analysis, the effect of randomization may be considered the conceptual-linguistic analogue of an \emph{increase in temperature}, accompanied by a \emph{word excitation process}. In the present framework, the associated disturbance of meaning coherence may play a role analogous to \emph{decoherence}: the redistribution of occupation numbers toward higher ranked energy levels provides an analogue of a word excitation process, and the resulting occupations display a greater resemblance to Maxwell--Boltzmann statistics. As in the original interpretation, interpreting this as the excitation of identified lexical items across levels would require the additional assumption that their ranks can be consistently tracked. This is an explanatory analogy, rather than a direct measurement of a physical temperature or a demonstration of a dynamical decoherence process in the lexical state.

Finally, the observation of a Bose--Einstein distribution alone does not fully characterize the meaning of a text. As emphasized in the original theoretical account, altering the positions of words can transform an intelligible story into a sequence that is difficult to understand without changing the occupation numbers and hence without changing its statistical description. Such a distribution therefore indicates meaning at a \emph{potential level}: the collection of words can be used to compose a meaningful story, although it may also be rearranged into an almost unintelligible text; their statistical distribution by itself does not determine the actual contextual organization. This distinction reinforces the role of contextual updating as the proposed mechanism linking the holistic formation of meaning and the collective statistical behaviour of words.

\end{document}